\documentclass[10pt,twocolumn,letterpaper]{article}

\usepackage{paperstyle}

\usepackage{graphicx}
\usepackage{cuted}
\usepackage{caption}
\usepackage{subcaption}
\usepackage{amsmath,amssymb}
\usepackage{booktabs}
\usepackage{array}
\usepackage{multirow}
\usepackage{xcolor}
\usepackage{placeins}
\usepackage[protrusion=true,expansion=true]{microtype}
\definecolor{linkblue}{rgb}{0.21,0.49,0.74}
\usepackage[pagebackref,breaklinks,colorlinks,allcolors=linkblue]{hyperref}
\usepackage[capitalize]{cleveref}

\newcommand{\OURS}{CADRoom3D}

\input{cuted_fix}
\usepackage{latexml}

\AddToHook{para/begin}{\looseness=-1}
\AtBeginDocument{\setlength{\abovedisplayskip}{3pt plus 1pt minus 1pt}\setlength{\belowdisplayskip}{3pt plus 1pt minus 1pt}\setlength{\abovedisplayshortskip}{0pt plus 1pt}\setlength{\belowdisplayshortskip}{2pt plus 1pt minus 1pt}}

\makeatletter
\renewcommand{\paragraph}{\@startsection{paragraph}{4}{\z@}{0.8ex \@plus 0.3ex \@minus 0.1ex}{-0.5em}{\normalsize\bfseries}}
\makeatother

\title{\vspace*{-24pt}\OURS: One Image, Shared Geometry, Structured Rooms}

\iflatexml
\author{Can G{\"u}meli\\Technical University of Munich \and Weihang Li\\Technical University of Munich, Munich Center for Machine Learning \and Luca Collorone\\Technical University of Munich \and Benjamin Busam\\Technical University of Munich, Munich Center for Machine Learning}
\date{Project page: \url{https://www.cangumeli.com/CADRoom3D/}}
\else
\author{Can G{\"u}meli$^{1}$ \qquad Weihang Li$^{1,2}$ \qquad Luca Collorone$^{1}$ \qquad Benjamin Busam$^{1,2}$\\
$^{1}$Technical University of Munich \qquad $^{2}$Munich Center for Machine Learning\\[10pt]
\url{https://www.cangumeli.com/CADRoom3D/}}
\fi

\begin{document}
\maketitle
\newcommand{\teasercaption}{\textbf{\OURS{} at a Glance.} Given an RGB image and its estimated instance masks, \OURS{} encodes the image once with a feed-forward geometry transformer to get shared geometry and features. For each object, \OURS{} retrieves a CAD model from the scene database  and regresses its 9-DoF pose. In the same pass, it predicts bounded planes for the visible walls and floors.}
\iflatexml
\begin{figure*}[t]
    \centering
    \includegraphics[width=0.99\linewidth]{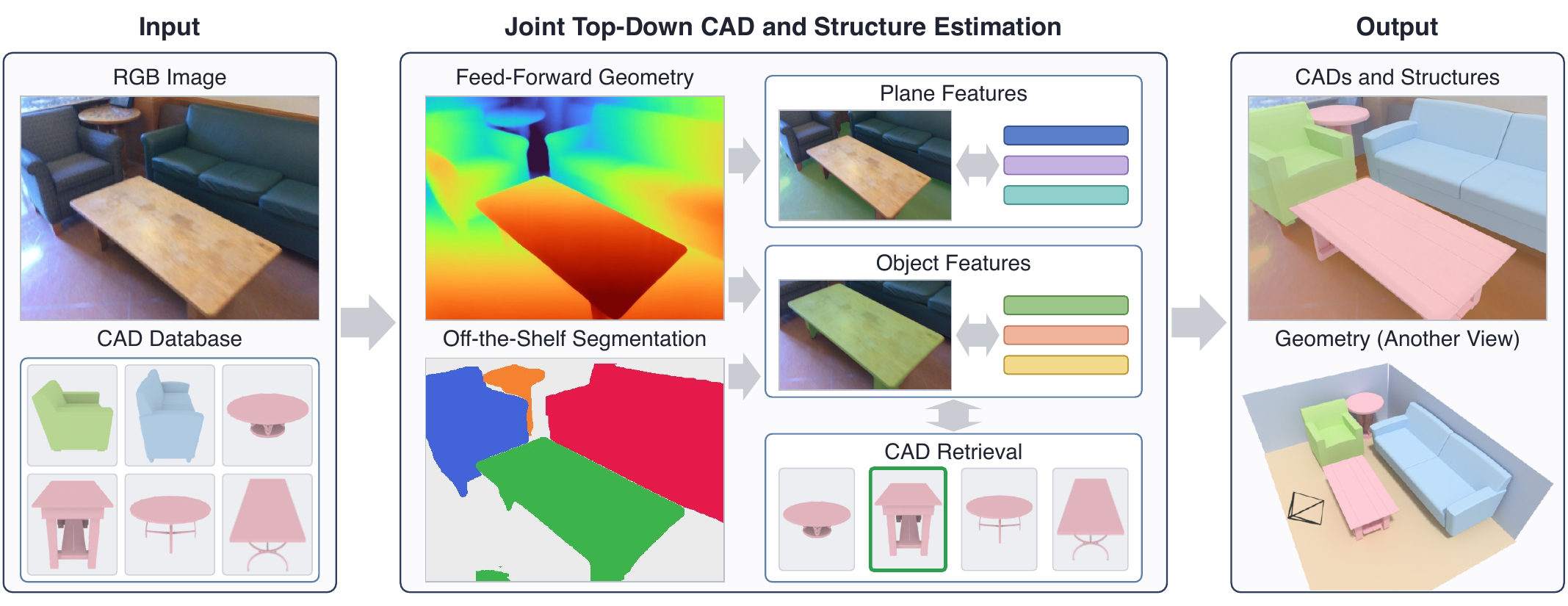}
    \caption{\teasercaption}
    \label{fig:teaser}
\end{figure*}
\else
\begin{strip}
    \centering
    \includegraphics[width=0.99\linewidth]{figures/overview.pdf}
    \captionsetup{hypcap=false}
    \captionof{figure}{\teasercaption}
    \captionsetup{hypcap=true}
    \label{fig:teaser}
\end{strip}
\fi

\begin{abstract}
\OURS{} recovers CAD objects and room structure from a single image in a feed-forward manner.
The result is a compact 3D representation of the scene in the image. 
Using shared scene-wide geometric features, \OURS{} performs object-normalized pose regression and produces CAD retrieval embeddings and plane sets. Lightweight heads sit on top of a feed-forward geometry transformer that serves as the image-level backbone.
To exploit retrieved shape information while accommodating imperfect matches, we combine CAD-free and CAD-conditioned pose hypotheses at little additional cost.
On ScanNet, \OURS{} improves the state of the art from 21.0\% to 35.4\% in retrieval-aware alignment accuracy and from 50.5\% to 69.6\% in camera-frustum plane AP. Our CAD alignment generalizes zero-shot, and our pose regression heads outperform state-of-the-art CAD-free and CAD-conditioned pose estimators. \OURS{} is fast, running in 63~ms (excluding segmentation) for an image containing 8 objects.
\end{abstract}

\section{Introduction}
\label{sec:introduction}

Reconstructing an indoor scene from a single RGB image as a compact set of reusable 3D assets is a long-standing goal of 3D scene understanding~\cite{izadinia2017im2cad,huang2018holistic}.
CAD model alignment~\cite{kuo2020mask2cad,engelmann2021points,gumeli2022roca,langer2022sparc,gao2024diffcad,sufleca2026} addresses the objects in such a scene: for each object in the image, it retrieves a semantically similar CAD model from a library~\cite{chang2015shapenet} and places it at the object's metric 9-DoF pose, given by a 3D translation, a 3D rotation, and an anisotropic 3D scale.
Unlike single-image reconstruction methods, which predict new object geometry and scene layout~\cite{gkioxari2019meshrcnn,nie2020total3d,dahnert2021panoptic}, possibly with generative models~\cite{hong2024lrm,huang2025midi,sam3d2025}, CAD alignment returns complete shapes that keep the identity and compact geometry of expert-created asset libraries.
Any information attached to the asset, such as articulation parameters for simulation~\cite{xiang2020sapien} or grasp annotations~\cite{eppner2021acronym}, therefore carries over to the reconstructed scene, making the result suitable for downstream tasks.
A complete room model usable for these purposes also requires the walls and floors that frame the objects. Our central insight is that shared scene geometry enables direct regression of both object poses and room structure.

Single-image CAD alignment is challenging: absolute scale is ambiguous, and objects appear under diverse viewpoints, occlusion, clutter, and lighting conditions.
Existing methods compensate for the limited 3D information of a single image with dedicated
learned 2D-3D correspondences followed by geometric registration~\cite{gumeli2022roca,sufleca2026}, iterative render-and-compare refinement~\cite{langer2022sparc}, or diffusion-based pose hypotheses~\cite{gao2024diffcad}.
In recent methods~\cite{gao2024diffcad,sufleca2026}, each object is processed in isolation. CAD alignment and room layout estimation have been studied jointly for RGB-D scans~\cite{avetisyan2020scenecad,huang2025litereality}, RGB videos~\cite{rozumnyi2023rooms}, early analysis-by-synthesis approaches~\cite{izadinia2017im2cad,huang2018holistic}, and modular systems~\cite{wu2025diorama}, but learning-based single-image CAD alignment methods~\cite{gumeli2022roca,langer2022sparc,gao2024diffcad,sufleca2026} predict objects only.

Feed-forward geometry transformers change this picture.
Models such as VGGT~\cite{wang2025vggt} and MapAnything~\cite{keetha2025mapanything} encode a whole image in a single pass into dense features and a point map, and thereby provide scene-wide geometric priors, whereas existing CAD alignment methods handle each object separately.
Recent object pose estimators already benefit from such geometric context, but still reason about one object at a time~\cite{li2025gcepose,li2026optpose}.
We argue that, on top of such a backbone, direct regression of object poses from scene features is a simpler and sufficient alternative to per-object optimization.

Pose estimators either incorporate shape information via CAD references~\cite{wang2026wapr,sufleca2026,wen2024foundationpose} or not~\cite{wang2019nocs,li2025gcepose,li2026optpose}. A retrieved CAD model provides additional shape information, but can be an imperfect match to the observed object, which motivates retaining a CAD-free estimate alongside a CAD-conditioned hypothesis and selecting between them using a learned confidence.

Motivated by these observations, we introduce CADRoom3D, illustrated at a high level in Fig.~\ref{fig:teaser}.
CADRoom3D encodes the image once with a feed-forward metric geometry transformer~\cite{keetha2025mapanything}.
Lightweight top-down heads then read from the shared features, so that object alignment and room structure prediction share one representation. For both object poses and bounded planes, we use a robust depth-normalized space for regression.
 For each object, complementary CAD-free and CAD-conditioned heads predict poses, with learned confidence selecting the final estimate. Additional CAD conditioning yields multiple candidates, evaluated separately using best-of-eight accuracy.
In parallel, a set prediction head decodes bounded planes for visible walls and floors.
As CADRoom3D consists only of regression and classification heads, without test-time optimization or generative modeling, it is fast to train and run.

On ScanNet~\cite{dai2017scannet}, CADRoom3D improves alignment accuracy from 29.0\% to 44.8\%, retrieval-aware alignment accuracy from 21.0\% to 35.4\%, and camera-frustum plane AP from 50.5\% to 69.6\%. It also generalizes zero-shot to Pix3D~\cite{sun2018pix3d} and SCRREAM~\cite{jung2024scrream} and processes an eight-object image in 86\,ms including segmentation.

In summary, our contributions are:
\begin{itemize}
\item \textbf{Shared Scene Geometry}. A single-image feed-forward model for CAD retrieval, object alignment, and bounded room structure estimation.
\item \textbf{Normalized Multi-Hypothesis Pose Prediction}. An object-normalized regression with complementary CAD-free and CAD-conditioned heads for confidence-based pose selection and inexpensive hypothesis generation.
\item \textbf{Accuracy and Efficiency}. State-of-the-art ScanNet~\cite{dai2017scannet} alignment and room structure results, zero-shot CAD alignment on Pix3D~\cite{sun2018pix3d} and SCRREAM~\cite{jung2024scrream}, and fast inference.
\end{itemize}

\section{Related Work}
\label{sec:related_work}

\paragraph{CAD Model Retrieval and Alignment.}
CAD retrieval and alignment have been studied extensively for RGB-D scans~\cite{avetisyan2019scan2cad,avetisyan2019end,avetisyan2020scenecad,langer2025fastcad,huang2025litereality}, RGB videos~\cite{maninis2022vid2cad,maninis2023cadestate,rozumnyi2023rooms}, and through single-image analysis-by-synthesis optimization~\cite{izadinia2017im2cad,huang2018holistic}.
For single images, Mask2CAD~\cite{kuo2020mask2cad} and Engelmann \etal~\cite{engelmann2021points} regress CAD poses on top of 2D semantic backbones, with Mask2CAD popularizing rendering-view-based CAD retrieval. Like Mask2CAD, we use pose regression and rendering-view-based retrieval, but with a feed-forward 3D geometry backbone and a depth-normalized regression space.
ROCA~\cite{gumeli2022roca} instead predicts dense 2D-3D correspondences from a single-image dense geometry encoder and solves a per-object Procrustes alignment. SPARC~\cite{langer2022sparc} extends ROCA with iterative sparse-correspondence render-and-compare refinement. Similar to these methods, we rely on dense geometry prediction, but for regression instead of test-time optimization.
DiffCAD~\cite{gao2024diffcad} recasts ROCA's optimization-based alignment as a generative problem, training diffusion models on synthetic data for zero-shot use and multiple alignment hypotheses.
ZeroCAD~\cite{arsomngern2025zeroshot} and SUFLECA~\cite{sufleca2026} target zero-shot alignment with test-time optimization, while SUFLECA substantially scales up pre-training.
Our method shows zero-shot capabilities without being pre-trained on large-scale or synthetic CAD alignment data and can produce multiple hypotheses without a probabilistic approach.

\paragraph{Joint CAD and Room Structure Estimation.}
SceneCAD~\cite{avetisyan2020scenecad} jointly estimates CAD objects and room layout in RGB-D scans, modeling their relations with a graph neural network.
Rozumnyi \etal~\cite{rozumnyi2023rooms} use a transformer to estimate generic 3D room structures from videos while learning only from 2D annotations.
Analysis-by-synthesis approaches jointly optimize CADs and layout from a single image~\cite{izadinia2017im2cad,huang2018holistic}.
Diorama~\cite{wu2025diorama} introduces a modular approach to the same single-image task by composing foundation models.
Like these works, we address CADs and layout structures together, but with a direct, feed-forward approach from a single RGB image.
Piecewise-planar methods~\cite{liu2018planenet,liu2019planercnn,shi2023planerectr,shi2025planerectr++} predict sets of pixel-aligned 3D planes, inspiring our planar layout prediction.

\paragraph{Feed-Forward Geometry Estimation.}
Recent geometry models predict dense 3D structure from images, from relative point maps~\cite{wang2024dust3r,leroy2024mast3r,wang2025vggt} to metric reconstruction~\cite{keetha2025mapanything}.
Existing CAD alignment methods use predicted geometry for registration or iterative fitting~\cite{gumeli2022roca,langer2022sparc,sufleca2026,gao2024diffcad}, whereas we use shared geometric features and object-normalized point maps for direct pose regression and bounded room-plane prediction.

\paragraph{Single-Image Object Pose Estimation.}
CAD alignment links object pose estimation and CAD retrieval.
We therefore draw on two complementary lines of work: CAD-free estimation, which relies on category and geometric priors, and CAD-referenced estimation, which exploits explicit shape references.
Among CAD-free methods, classical top-down works use camera-normalized pose regression~\cite{brazil2023omni3d} or category-level-correspondence-based optimization~\cite{wang2019nocs,krishnan2024omninocs}.
Modern methods leverage object-crop-level architectures based on semantic, keypoint, and geometry features~\cite{chen2024secondpose,lin2024instance,li2025gcepose} or on geometry transformers~\cite{li2026optpose}.
Our method combines a classical top-down design with a modern geometry-transformer-based design.
CAD-referenced methods constrain pose with an explicit object model, using render-and-compare optimization~\cite{labbe2023megapose,wang2026wapr}, neural object representations~\cite{wen2024foundationpose}, or generative models~\cite{hamza2026flose}. 
Several methods condition on matching reference object views instead of full object models~\cite{gumeli2023objectmatch,corsetti2024open,liu2025one2any,lee2025any6d}. 
Our method incorporates a shape-referenced head that can handle potentially mismatched retrievals.

\paragraph{Single-Image 3D Scene Reconstruction.}
Single-image reconstruction methods predict object meshes~\cite{gkioxari2019meshrcnn}, jointly recover objects and room layout orientation~\cite{nie2020total3d}, or reconstruct volumetric semantic scenes~\cite{dahnert2021panoptic}. Recent approaches generate scenes from a single image object by object~\cite{sam3d2025} or jointly for multiple objects~\cite{huang2025midi}. These methods predict new geometry; CADRoom3D instead retrieves and aligns existing CAD assets alongside room structure, preserving asset identity and associated annotations.

\section{Method}
\label{sec:method}

\begin{figure*}[t]
    \centering
    \includegraphics[width=0.99\textwidth]{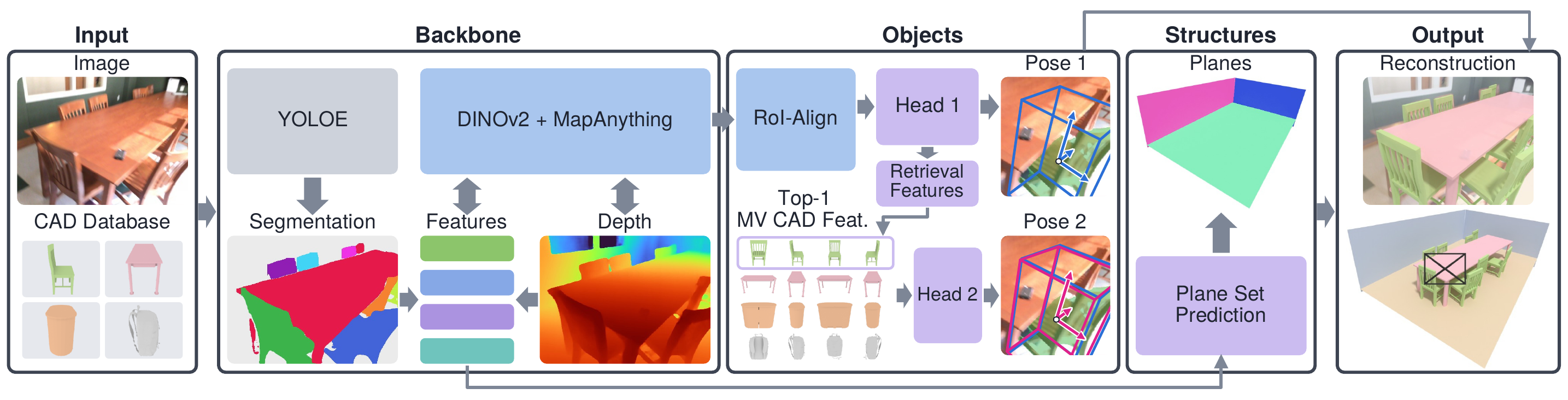}
    \vspace{-0.11cm}
    \caption{\textbf{Method Overview.}
    \OURS{} encodes the image once with DINOv2 and MapAnything~\cite{oquab2024dinov2,keetha2025mapanything}, which gives metric depth and scene features.
    For each segmented object, it reads out region features with RoIAlign~\cite{he2017maskrcnn}.
    Head~1 maps them to a 9-DoF pose $\langle t, q, s \rangle$ and a retrieval embedding, which selects a CAD model from the scene database.
    Head~2 takes the features of the retrieved CAD model and predicts an additional, retrieval-augmented pose.
    In parallel, a plane set transformer decodes the walls and floors from the same scene features.
   }
    \label{fig:overview}
\end{figure*}

\subsection{Overview}
\label{sec:overview}
Given an RGB image $I$, optional intrinsics $K$, and a CAD database $\mathcal{S}$, CADRoom3D predicts a CAD model $S_i \in \mathcal{S}$ and a metric 9-DoF pose $P_i=(t_i,q_i,s_i)$ for each object. A canonical CAD point $x$ is mapped to camera coordinates as
\[
x_{\mathrm{cam}} = R(q_i)\operatorname{diag}(s_i)x+t_i,
\]
where $t_i \in \mathbb{R}^3$ is translation, $q_i$ is a unit quaternion, and $s_i \in \mathbb{R}_{>0}^3$ contains anisotropic scale factors. The model also predicts visible room structure as a set of bounded 3D planes.

As shown in \cref{fig:overview}, MapAnything~\cite{keetha2025mapanything} encodes the image once into scene features and a metric point map (\cref{sec:encoding}).
Each object reads a token sequence from these maps, together with its points in a normalized frame (\cref{sec:object_encoding}).
Two transformer heads map this sequence to poses, the first also outputting a retrieval embedding and the second additionally conditioned on the retrieved CAD model (\cref{sec:object_heads}).
In parallel, a set prediction head decodes bounded planes from the same features (\cref{sec:structure}).
All components are feed-forward and trained in two stages, first for the objects and then for the planes.

\subsection{Image Encoding}
\label{sec:encoding}

\paragraph{Segmentation.}
At inference, a YOLOE~\cite{wang2025yoloe} model fine-tuned on our CAD categories provides object masks $m_i$ and boxes $b_i$.
YOLOE is used only at inference time; we train with ground-truth masks and randomly jittered boxes, so our model does not depend on a particular segmenter.

\paragraph{Scene Encoding.}
MapAnything combines a DINOv2 encoder~\cite{oquab2024dinov2}, a transformer that shares information across tokens, and a DPT head~\cite{ranftl2021dpt}.
We take its encoder features $F_{\text{dino}}$, the features $F_{\text{geo}}$ after the information-sharing transformer, its global scale token $f_{\text{glob}}$, and its metric point map $D$ in camera coordinates.
The token map $F = [F_{\text{dino}}; F_{\text{geo}}]$ is the shared scene representation read by both the objects and the planes.

\paragraph{Intrinsics.}
We withhold $K$ for half of the training images, so that \OURS{} works with and without calibration.
When $K$ is given, we rescale the point map as $D \leftarrow (f_K / \hat{f})\, D$, where $f_K$ is the given and $\hat{f}$ the predicted focal length.

\paragraph{Fine-Tuning the Backbone.}
We fine-tune MapAnything, except its DINOv2 encoder, with its own depth loss $\mathcal{L}_{\text{MA}}$.
The object losses also reach $F_{\text{geo}}$ and $f_{\text{glob}}$, while $D$ enters the object heads under a stop-gradient.

\subsection{Object Encoding}
\label{sec:object_encoding}
For object $i$, we read an $8 \times 8$ feature grid $F^{\text{roi}}_i = \mathrm{RoIAlign}(F, b_i)$~\cite{he2017maskrcnn}.
We normalize the points $\mathcal{P}_i \subset D$ inside $m_i$ as $\hat{p} = (p - c_i)/\gamma_i$, with centroid $c_i$ and robust radius $\gamma_i = Q_{n}\big(\{\lVert p - c_i \rVert\}_{p \in \mathcal{P}_i}\big)$, where $Q_{n}$ is the $n$-quantile.
Normalization centers the predicted points and sets their $n$-quantile radius to one.
Each grid cell $k$ becomes a token $x_{i,k} = \mathrm{Embed}(F^{\text{roi}}_{i,k}, \hat{p}_{i,k}, a_{i,k}, \gamma_i) + e_k$, where $\hat{p}_{i,k}$ is the pooled normalized geometry, $a_{i,k}$ the mask coverage, $\mathrm{Embed}$ a sum of per-input MLPs and $e_k$ a learned position embedding.
The object sequence appends embeddings of $f_{\text{glob}}$ and of the normalized intrinsics $\kappa$ (which include a flag for whether $K$ was given), followed by four learned readout tokens,
\begin{equation}
    T_i = \big[ x_{i,1:64},\, \phi_{g}(f_{\text{glob}}),\, \phi_{K}(\kappa),\, r_t, r_q, r_s, r_z \big].
\end{equation}

\subsection{Retrieval and Pose with Complementary Heads}
\label{sec:object_heads}

\paragraph{CAD-Free Head.}
A 6-layer transformer encoder processes $T_i$, and its outputs at the readout positions give $h^{t}_i$, $h^{q}_i$, $h^{s}_i$ and $h^{z}_i$.
Since this head never sees a CAD model, we call it the CAD-free head.
It regresses the pose in the normalized frame, $\hat{t}_i = \mathrm{MLP}_t(h^{t}_i)$ and $\hat{s}_i = \exp(\mathrm{MLP}_s(h^{s}_i))$, and maps it back to metric space as $t_i = \gamma_i \hat{t}_i + c_i$ and $s_i = \gamma_i \hat{s}_i$.
The rotation $q_i$ is the output of $\mathrm{MLP}_q(h^{q}_i)$ normalized to unit length.
We supervise the pose with
\begin{equation}
    \mathcal{L}_{\text{pose}} = \lVert \hat{t}_i - \hat{t}^{*}_i \rVert_1 + \lVert q_i - q^{*}_i \rVert_1 + \lVert \log \hat{s}_i - \log \hat{s}^{*}_i \rVert_1,
\end{equation}
where, for a symmetric object, $q^{*}_i$ is the equivalent ground-truth rotation closest to the prediction. We explicitly enforce consistent quaternion signs, $q^{*}_i \leftarrow \mathrm{sign}\big(q_i^{\top} q^{*}_i\big)\,q^{*}_i$.
Unlike correspondence-based CAD alignment~\cite{gumeli2022roca,langer2022sparc}, we directly regress pose without geometric registration. Unlike previous regression approaches~\cite{kuo2020mask2cad,maninis2022vid2cad,engelmann2021points}, we express translation and extent targets in an object-normalized frame.

\paragraph{Retrieval.}
The CAD-free head also predicts a unit embedding $z_i \propto \mathrm{MLP}_z(h^{z}_i)$.
Each CAD model $S$ is described by $g_S \propto \sum_{v} E(R_v(S))$, the normalized sum of frozen DINOv2 features $E$ of $V = 4$ rendered views $R_v(S)$.
We train with $\mathcal{L}_{\text{ret}} = 1 - \langle z_i, g_{S^{*}_i} \rangle$ for the ground-truth CAD $S^{*}_i$, and retrieve $S_i = \arg\max_{S \in \mathcal{C}_i} \langle z_i, g_S \rangle$ among the candidates $\mathcal{C}_i$. Here, $\mathcal{C}_i$ denotes the candidate CAD pool supplied for object $i$; in our ScanNet evaluation, candidates come from the scene-specific CAD pool.

\paragraph{Correctness Score.}
Each pose head also predicts the probability $\rho_i$ that its pose meets the thresholds $20^{\circ}$, 20\,cm, and 20\%~\cite{avetisyan2019scan2cad}, trained with a binary cross-entropy $\mathcal{L}_{\text{corr}}$.

\paragraph{CAD-Conditioned Head.}
To exploit the shape of a retrieved CAD, a second head with the same architecture and separate weights reads $T^{\text{aug}}_i(S) = [T_i, c_1(S), \dots, c_V(S)]$, with view tokens $c_v(S) = W_c\, E(R_v(S)) + u_v$ from a linear projection $W_c$ and view embeddings $u_v$.
To accommodate imperfect retrieval, we train this head with either the annotated CAD or a randomly sampled CAD, while retaining the annotated object's pose as the target. The head predicts a second pose and correctness score with the same losses, and a probability $s^{\text{match}}_i(S)$ that $S$ is the correct CAD and not a random CAD, trained with $\mathcal{L}_{\text{match}}$.  At inference, learned correctness scores select between the CAD-free and CAD-conditioned predictions. Formally, we keep the pose of the more confident head, $P_i = P^{h^{*}}_i$ with $h^{*} = \arg\max_{h \in \{\text{free}, \text{aug}\}} \rho^{h}_i$. Conditioning on multiple candidate CADs provides additional pose hypotheses.

\paragraph{Additional Retrieval Hypothesis.}
The augmented head also enables a geometric retrieval.
We place each candidate $S \in \mathcal{C}_i$ with the pose predicted for it and measure the one-sided Chamfer distance from the back-projected depth points $D_i$ of the segment to its surface $Y_i(S)$,
\begin{equation}
    S^{\text{cd}}_i = \arg\min_{S \in \mathcal{C}_i} \frac{1}{|D_i|} \sum_{x \in D_i} \min_{y \in Y_i(S)} \lVert x - y \rVert_2 .
\end{equation}
The match probability then picks $\hat{S}_i = \arg\max_{S} s^{\text{match}}_i(S)$ over $S \in \{S_i, S^{\text{cd}}_i\}$, with no threshold and no extra training.

\paragraph{Object Loss.}
Summing over both heads $h$, $\mathcal{L}_{\text{obj}} = \sum_{h} ( \mathcal{L}^{h}_{\text{pose}} + \lambda_{\text{corr}}\,\mathcal{L}^{h}_{\text{corr}} ) + \mathcal{L}_{\text{ret}} + \mathcal{L}_{\text{aux}}$, where $\mathcal{L}_{\text{aux}}$ combines $\mathcal{L}_{\text{match}}$, a CAD category classification, and a regression of the depth scale error from $f_{\text{glob}}$.

\subsection{Room Structure Prediction}
\label{sec:structure}

\paragraph{Plane Representation.}
Each structural element is a bounded plane $\Pi = (n, d, o, a, w)$ with unit normal $n$, offset $d > 0$, rectangle center $o$ on the plane ($n^{\top} o = d$), first in-plane axis $a \perp n$ that encodes the orientation of the bounded plane, and rectangle extents $w \in \mathbb{R}^2$ that encode the plane bounds. 
Hence, $a$ and $w$ turn an otherwise infinite plane into an oriented rectangle.
Each plane also has a class, wall or floor, and a visibility mask in the image.

\paragraph{Plane Decoder.}
Following DETR~\cite{carion2020detr}, a 4-layer transformer decoder refines $Q = 7$ learned queries against a memory $M = \mathrm{Linear}(F) + \mathrm{PE} + \phi_n(N)$ with one token per cell of the shared token map $F$.
Here $\mathrm{PE}$ is a 2D sine position embedding and $N$ is a per-pixel normal map computed from finite differences of the predicted depth map $D$ under a stop-gradient.
After every layer, shared heads map each query $j$ to class logits (including a no-plane class), mask logits on the token grid, and the plane geometry.

Like the object geometry, the plane geometry is scale-free: with the median predicted depth $d_{\text{ref}}$, we set $d_j = e^{\beta_j} d_{\text{ref}}$ and $w_j = e^{\eta_j} d_{\text{ref}}$, and place the center $o_j = d_j\, \omega(u_j) / (n_j^{\top} \omega(u_j))$ on the camera ray $\omega(u_j)$ through a predicted pixel $u_j$, so it lies on the plane by construction. We clamp near-zero ray-normal dot products and flip the normals of ones with negative dot products.

\paragraph{Plane Objective.}
We match predictions to ground-truth planes with the Hungarian algorithm~\cite{kuhn1955hungarian}, using a cost that combines class probability, plane parameters, rectangle corners, and masks.
The plane loss $\mathcal{L}_{\text{plane}}$ applies a classification loss to all queries as well as geometric and mask losses to the matched pairs, after every decoder layer.
We obtain per-image ground truth from the SceneCAD layouts~\cite{avetisyan2020scenecad} by clipping each layout polygon to the camera frustum and keeping the polygons visible in the image according to the ground-truth sensor depths.

\paragraph{Training Stages.}
Since objects and planes converge at different speeds, we train in two stages.
The first stage fine-tunes MapAnything and trains the object heads with $\mathcal{L}_{1} = \mathcal{L}_{\text{obj}} + \lambda_{\text{MA}}\,\mathcal{L}_{\text{MA}}$.
The second stage freezes both and trains only the plane decoder with $\mathcal{L}_{2} = \mathcal{L}_{\text{plane}}$ on the images with a layout annotation.
The plane decoder thus reuses the features learned for the objects and leaves the object predictions unchanged.

\section{Experiments}
\label{sec:experiments}

\begin{table*}[t]
    \centering
    \footnotesize
    \setlength{\tabcolsep}{3pt}
    \setlength{\aboverulesep}{0pt}
    \setlength{\belowrulesep}{0pt}
    \setlength{\extrarowheight}{1.5pt}
    \caption{\textbf{CAD Alignment on ScanNet.}
    Alignment and retrieval-aware alignment accuracy (\%) on the ScanNet validation images with SCANnotate annotations, for the nine object classes of ROCA~\cite{gumeli2022roca}.  
    All methods retrieve from the same scene CAD pools and use the ground-truth intrinsics.
    DiffCAD is a probabilistic method, so we compare it to \OURS{} at the same number of pose hypotheses (\#Hyp.), where an object counts as correct if any hypothesis passes.
    The best result of each block is in bold, and the second best of each single-hypothesis block is underlined.}
    \label{tab:alignment}
    \begin{tabular}{c l c ccccccccc|cc}
        \toprule
        & Method & \#Hyp. & bathtub & bed & bin & bookshelf & cabinet & chair & display & sofa & table & class avg. & inst. avg. \\
        \midrule
        \multirow{6}{*}{\rotatebox[origin=c]{90}{\shortstack{Alignment\\Accuracy}}} & ROCA~\cite{gumeli2022roca} & 1 & 27.1 & 12.7 & 16.9 & 11.3 & \underline{21.3} & 49.6 & 14.3 & 22.2 & 18.7 & 21.6 & 27.0 \\
        & SPARC~\cite{langer2022sparc} & 1 & \underline{49.0} & \underline{24.4} & 16.9 & \underline{17.9} & 19.8 & \underline{65.4} & \underline{16.5} & \underline{29.7} & \underline{21.1} & \underline{29.0} & \underline{34.4} \\
        & SUFLECA~\cite{sufleca2026} & 1 & 40.6 & 22.5 & \underline{21.5} & 9.3 & 19.6 & 49.8 & 14.3 & 28.9 & 15.6 & 24.7 & 27.4 \\
        & \OURS{} (Ours) & 1 & \textbf{69.8} & \textbf{32.4} & \textbf{35.4} & \textbf{31.0} & \textbf{45.7} & \textbf{71.2} & \textbf{29.7} & \textbf{50.2} & \textbf{37.7} & \textbf{44.8} & \textbf{48.9} \\
        \cmidrule(l){2-14}
        & DiffCAD~\cite{gao2024diffcad} & 8 & 39.6 & 17.4 & 21.5 & 15.8 & 19.4 & 62.2 & 18.7 & 48.5 & 16.0 & 28.8 & 32.7 \\
        & \OURS{} (Ours) & 8 & \textbf{69.8} & \textbf{36.6} & \textbf{35.4} & \textbf{33.4} & \textbf{48.1} & \textbf{73.4} & \textbf{31.9} & \textbf{51.9} & \textbf{41.0} & \textbf{46.8} & \textbf{51.4} \\
        \midrule
        \multirow{6}{*}{\rotatebox[origin=c]{90}{\shortstack{Retrieval-Aware\\Accuracy}}} & ROCA~\cite{gumeli2022roca} & 1 & 11.5 & 8.5 & 6.2 & 6.3 & 12.5 & 29.3 & 6.6 & 19.2 & 9.6 & 12.2 & 15.7 \\
        & SPARC~\cite{langer2022sparc} & 1 & 37.5 & \underline{16.9} & \underline{15.4} & \underline{14.0} & 13.6 & \underline{43.7} & 6.6 & \underline{27.2} & \underline{14.3} & \underline{21.0} & \underline{24.0} \\
        & SUFLECA~\cite{sufleca2026} & 1 & \underline{39.6} & \underline{16.9} & \underline{15.4} & 8.4 & \underline{16.2} & 39.6 & \underline{8.8} & 22.6 & 12.1 & 20.0 & 21.9 \\
        & \OURS{} (Ours) & 1 & \textbf{67.7} & \textbf{23.5} & \textbf{27.7} & \textbf{20.6} & \textbf{34.9} & \textbf{54.6} & \textbf{17.6} & \textbf{44.8} & \textbf{27.4} & \textbf{35.4} & \textbf{37.4} \\
        \cmidrule(l){2-14}
        & DiffCAD~\cite{gao2024diffcad} & 8 & 37.5 & 10.8 & 12.3 & 9.3 & 10.8 & 40.7 & 13.2 & 42.7 & 10.3 & 20.8 & 22.0 \\
        & \OURS{} (Ours) & 8 & \textbf{69.8} & \textbf{34.7} & \textbf{30.8} & \textbf{26.6} & \textbf{40.3} & \textbf{64.6} & \textbf{25.3} & \textbf{49.0} & \textbf{36.5} & \textbf{42.0} & \textbf{45.3} \\
        \bottomrule
    \end{tabular}
    \vspace{0.2em}
\end{table*}

\begin{figure*}[t]
    \centering
    \includegraphics[width=0.90\textwidth]{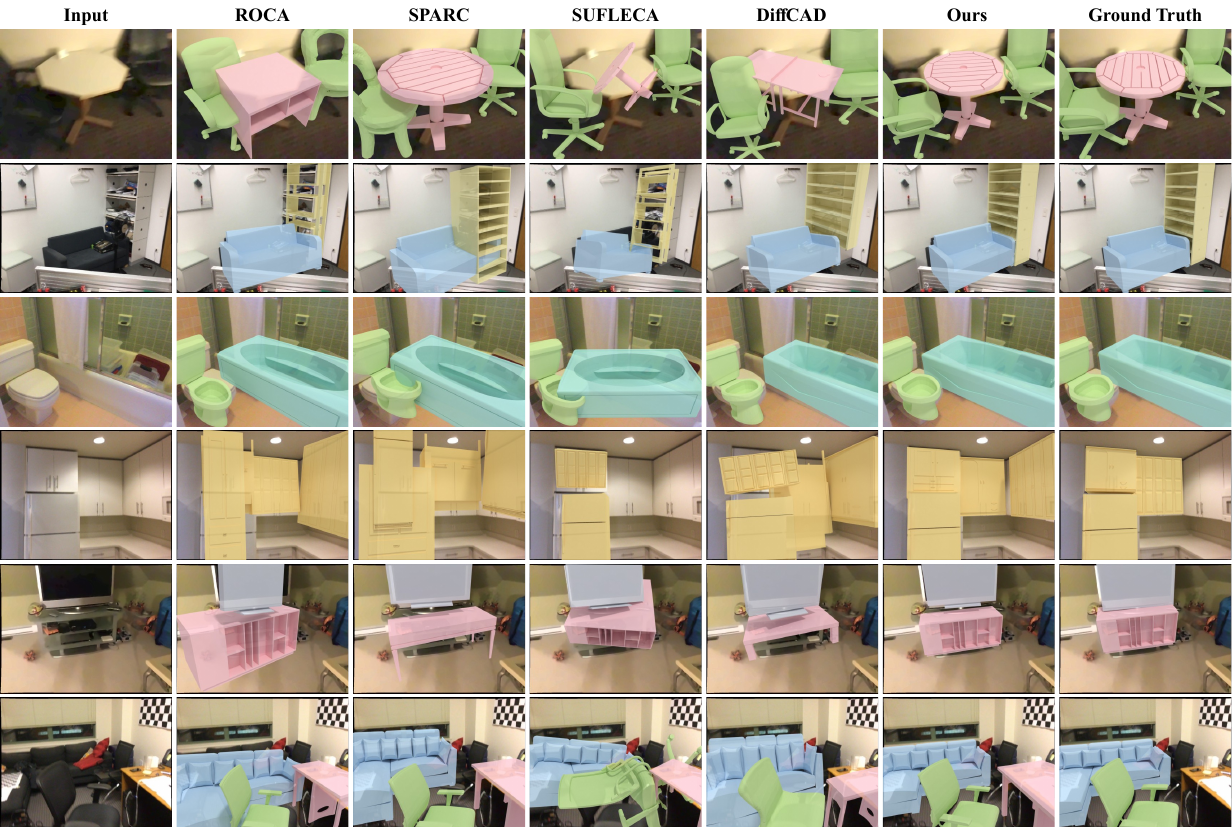}
    \caption{\textbf{Qualitative Comparison on ScanNet.} Each row shows one input image, the CAD models placed by ROCA, SPARC, SUFLECA, DiffCAD, and \OURS{}, and the ground truth. Colors encode the object category.}
    \label{fig:qualitative}
\end{figure*}

\subsection{Implementation Details}
\label{sec:implementation}
We implement \OURS{} in PyTorch~\cite{paszke2019pytorch}, starting from the released MapAnything-Apache weights with randomly initialized heads.
The first stage runs for 100k iterations on ScanNet~\cite{dai2017scannet} and ScanNet++~\cite{yeshwanth2023scannetpp} with SCANnotate annotations~\cite{ainetter2023scannotate,rao2025leveraging}, drawing 60\% of the batches from ScanNet and 40\% from ScanNet++.
Each batch has 16 images with up to 8 objects per image, subsampled if there are more.
We use AdamW~\cite{loshchilov2019adamw} with cosine decay and learning rates of $2 \times 10^{-4}$ for the heads and $2 \times 10^{-5}$ for MapAnything; training takes about 75~hours on a single NVIDIA RTX 3090 Ti.
The plane stage then runs for 20k iterations on the ScanNet images with a SceneCAD layout, with 16 images per batch and a learning rate of $2 \times 10^{-4}$. We use $n=0.98$ for the depth quantile normalization, and $\lambda_{corr}=0.2$. In plane prediction geometry normalization, we clamp log extents to $[-6, 6]$ and ray-normal cosine minimum to $0.05$.

\subsection{Data and Evaluation}
\label{sec:evaluation}

\paragraph{Data.}
We evaluate on the ScanNet25k~\cite{dai2017scannet} validation images, with the per-image CAD annotations of SCANnotate~\cite{ainetter2023scannotate}, and report results on ROCA's~\cite{gumeli2022roca} nine object classes.
Following DiffCAD~\cite{gao2024diffcad}, we keep objects whose box center lies in the image and whose visible footprint is at least 10\%.
For room structure, we use the SceneCAD layouts~\cite{avetisyan2020scenecad} of the same images.
None of the validation scenes is used for training, either by our model or by MapAnything~\cite{keetha2025mapanything}. We use the same objects for the comparison with object pose estimators. In room structure estimation, we evaluate on the ScanNet validation subset from PlaneRecTR++~\cite{shi2025planerectr++}.
To evaluate zero-shot CAD alignment, we build a 9-DoF version of the Pix3D S1 split~\cite{sun2018pix3d,gkioxari2019meshrcnn} using a depth estimator that neither of the zero-shot methods uses~\cite{wang2025moge}. We also evaluate zero-shot on SCRREAM data~\cite{jung2024scrream} by registering canonical spaces and poses for scanned objects to images. SCRREAM has a textured shape database, so we use zero-shot OSCAR~\cite{pulli2026oscar} retrievals for all evaluated methods.

\paragraph{CAD Alignment Metrics.}
We use a per-image variant of the Scan2CAD protocol~\cite{avetisyan2019scan2cad}.
Each method retrieves CAD models from the scene's CAD pool, using each CAD at most as often as it occurs in the scene.
A prediction matches a ground-truth object when its CAD belongs to the object's category and its rotation, translation, and scale errors are below $20^{\circ}$, 20\,cm, and 20\%. In the zero-shot Pix3D~\cite{sun2018pix3d} and SCRREAM~\cite{jung2024scrream} cases, due to the camera's metric ambiguity and the relative simplicity of the viewpoints, we use $10^{\circ}$ thresholds for translation direction, rotation, and scale aspect ratio.
\emph{Alignment accuracy} is the fraction of matched objects, and \emph{retrieval-aware alignment accuracy} additionally requires the retrieved CAD to be the annotated one.

\paragraph{Pose Estimation Metrics.}
To compare with object pose estimators, we evaluate each object's pose on its ground-truth segment, without detection or retrieval.
\emph{Pose accuracy} is the fraction of objects whose pose passes the thresholds of our alignment metric.
In the 9-DoF setting, every method predicts the full pose.
In the 6-DoF setting, methods additionally receive the ground-truth depth and scale, matching the input of CAD-aware pose estimators such as WAPR~\cite{wang2026wapr}.

\paragraph{Room Structure Metrics.}
A predicted plane matches a ground-truth plane of the same class when its normal error is at most $20^{\circ}$, its offset error is at most 20\,cm, and the two bounded rectangles have $\mathrm{IoU} \geq 0.25$.
We report the average precision (AP) over walls and floors under two versions of the extent test.
AP$_{\text{full}}$ compares against the full SceneCAD planes, which extend behind the objects of the room.
AP$_{\text{frustum}}$ clips both planes to the camera frustum, the ground-truth plane to the range of the sensor depth, and the predicted plane to the range of its own predicted depth.
AP$_{\text{loc}}$ drops the extent test and checks only the normal and the offset.

\subsection{CAD Alignment}
\label{sec:exp_alignment}

\paragraph{Baselines.}
We compare against ROCA~\cite{gumeli2022roca}, SPARC~\cite{langer2022sparc}, DiffCAD~\cite{gao2024diffcad}, and SUFLECA~\cite{sufleca2026}.
All except SUFLECA are trained on SCANnotate~\cite{ainetter2023scannotate,rao2025leveraging}, and SUFLECA is evaluated in its released zero-shot setup.
DiffCAD is a probabilistic diffusion model, so we report its single-prediction and best-of-eight accuracy separately, and compare the latter against \OURS{} with eight hypotheses from its CAD-conditioned head.

\paragraph{Results.}
As shown in \cref{tab:alignment}, \OURS{} substantially improves over all single-hypothesis alignment baselines.
Over the strongest one, SPARC, it raises the category-average alignment accuracy from 29.0\% to 44.8\% and the retrieval-aware alignment accuracy from 21.0\% to 35.4\%.
With eight hypotheses, it also improves over DiffCAD, from 28.8\% to 46.8\% in alignment and from 20.8\% to 42.0\% in retrieval-aware alignment accuracy.
Our additional pose and geometric retrieval hypotheses (\cref{sec:object_heads}) increase best-of-eight retrieval-aware accuracy from 35.4\% to 42.0\%.

\cref{fig:qualitative} shows that \OURS{} is more robust than the baselines on difficult images.
It aligns partially occluded objects and objects in cluttered scenes, where the baselines often place the CAD model with a wrong orientation or extent.
It also stays accurate under poor lighting and motion blur, as in the first row, where all baselines misalign the table or chairs.

\begin{table}[t]
    \centering
    \footnotesize
    \setlength{\tabcolsep}{4pt}
    \caption{\textbf{Zero-Shot CAD Alignment on Pix3D and SCRREAM.} Category-average alignment (Align.) and retrieval-aware alignment (Retr.) accuracy (\%), computed with the dataset-specific metrics in~\cref{sec:evaluation}. SUFLECA includes Pix3D in its training mixture, so it is not evaluated on Pix3D (--). The best result is bold, the second best is underlined.}
    \label{tab:pix3d_scrream}
    \begin{tabular}{l cc cc}
        \toprule
        & \multicolumn{2}{c}{Pix3D} & \multicolumn{2}{c}{SCRREAM} \\
        \cmidrule(lr){2-3} \cmidrule(lr){4-5}
        Method & Align. & Retr. & Align. & Retr. \\
        \midrule
        SPARC~\cite{langer2022sparc} & 13.2 & 2.4 & 32.0 & 26.9 \\
        DiffCAD~\cite{gao2024diffcad} & \underline{28.1} & \underline{11.6} & 20.7 & 18.6 \\
        SUFLECA~\cite{sufleca2026} & -- & -- & \underline{41.2} & \underline{35.8} \\
        CADRoom3D (Ours) & \textbf{54.3} & \textbf{25.0} & \textbf{68.0} & \textbf{59.6} \\
        \bottomrule
    \end{tabular}
    \vspace{-0.1em}
\end{table}

\begin{figure}[t]
    \centering
    \includegraphics[width=0.93\linewidth]{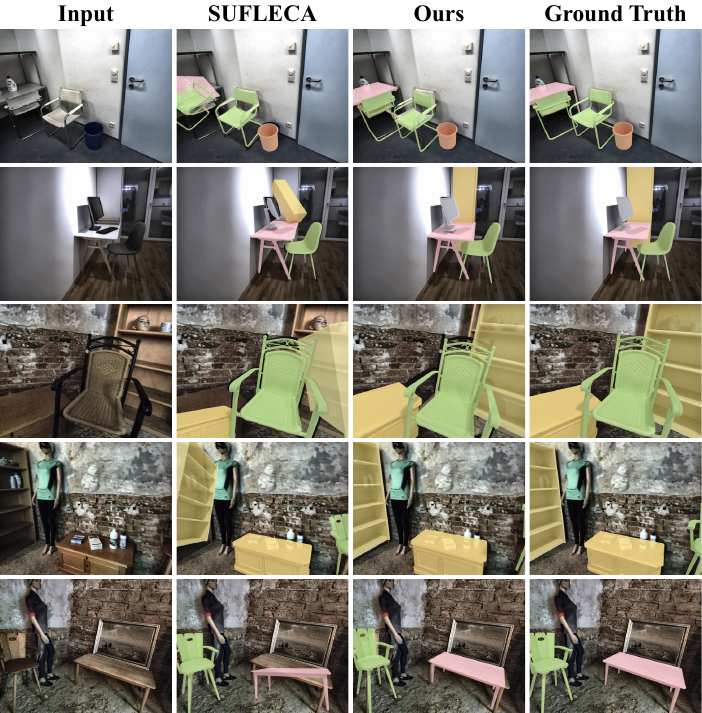}
    \caption{\textbf{Zero-Shot CAD Alignment on SCRREAM.} Qualitative comparison of \OURS{} with the second-best method SUFLECA. Images are histogram-equalized for better visibility. }
    \label{fig:comparison_scrream}
\end{figure}

\paragraph{Zero-Shot CAD Alignment.} \cref{tab:pix3d_scrream} shows our method's zero-shot generalization to the 9-DoF Pix3D~\cite{sun2018pix3d} and SCRREAM~\cite{jung2024scrream}.
Fig.~\ref{fig:comparison_scrream} shows our method's rotational robustness in challenging SCRREAM scenes involving unusual lighting, occlusion, and human mannequin placements. 
Despite being trained only on the ScanNet series~\cite{dai2017scannet,yeshwanth2023scannetpp} for CAD alignment, our method still outperforms DiffCAD and SUFLECA, which leverage additional alignment pre-training.

\begin{table}[t]
    \centering
    \footnotesize
    \setlength{\tabcolsep}{3.5pt}
    \captionsetup[subtable]{skip=2pt}
    \caption{\textbf{Comparison with Object Pose Estimation on ScanNet.} Pose accuracy (\%) with ground-truth segments. (a)~CAD-free 9-DoF: the heads of OPT-Pose are retrained on our top-down architecture. (b)~CAD-based 6-DoF: both methods use the ground-truth depth and scale, and WAPR runs zero-shot.}
    \label{tab:pose}
    \begin{subtable}[t]{0.52\linewidth}
        \centering
        \caption{CAD-Free 9-DoF.}
        \label{tab:pose_9dof}
        \begin{tabular}{l c}
            \toprule
            Method & Pose acc. \\
            \midrule
            OPT-Pose~\cite{li2026optpose} & 35.7 \\
            Head 1 (Ours) & \textbf{44.4} \\
            \bottomrule
        \end{tabular}
    \end{subtable}\hfill
    \begin{subtable}[t]{0.45\linewidth}
        \centering
        \caption{CAD-Based 6-DoF.}
        \label{tab:pose_6dof}
        \begin{tabular}{l c}
            \toprule
            Method & Pose acc. \\
            \midrule
            WAPR~\cite{wang2026wapr} & 45.6 \\
            Head 2 (Ours) & \textbf{60.4} \\
            \bottomrule
        \end{tabular}
    \end{subtable}
    \vspace{-2pt}
\end{table}

\begin{figure}[t]
    \centering
    \centering\includegraphics[width=0.85\linewidth]{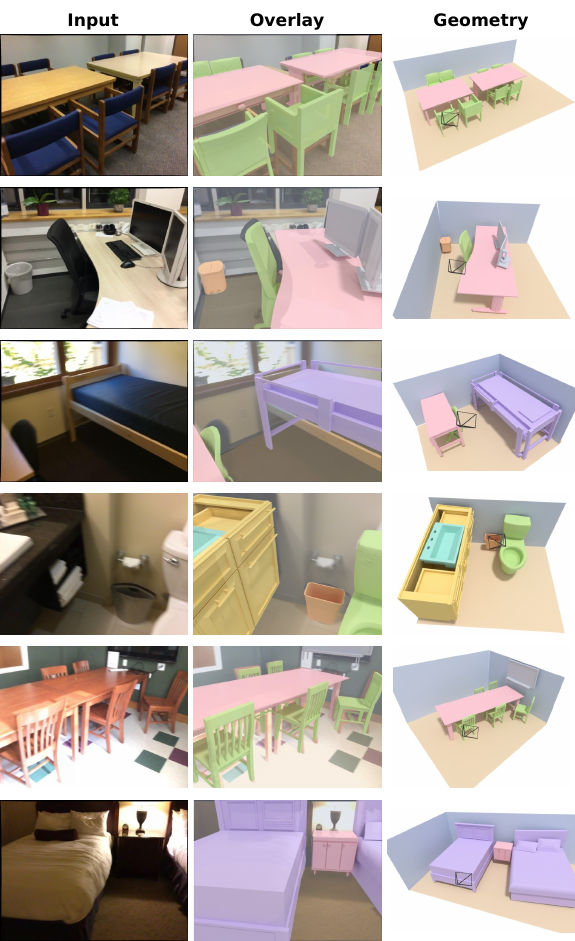}
    \caption{\textbf{Results on ScanNet.} Input, overlay of the predicted CAD models and room structure, and the geometry from a zoomed-out view. Our method shows promising CAD alignment and structure estimation in diverse, occluded, and crowded scenes with varying room semantics and lighting.}
    \label{fig:gallery_scannet}
\end{figure}

\paragraph{Comparison with Object Pose Estimation.}
We compare \OURS{} with object pose estimators using the pose accuracy of \cref{sec:evaluation}.
For 9-DoF pose estimation, we retrain the heads of OPT-Pose~\cite{li2026optpose} on our top-down architecture and compare OPT-Pose with our CAD-free head.
For CAD-conditioned pose estimation, we compare our retrieval-augmented head with WAPR~\cite{wang2026wapr}. WAPR runs zero-shot and refines the pose of a known object against renders of its mesh.
As shown in \cref{tab:pose}, our simple and robust design outperforms state-of-the-art object pose estimators in the furniture domain.

\begin{table}[t]
    \centering
    \footnotesize
    \setlength{\tabcolsep}{3pt}
    \caption{\textbf{Timing Comparison on an RTX 3090 Ti.}}
    \label{tab:timing}
    \vspace{-0.1cm}
    \begin{tabular}{l l c c c}
        \toprule
        Method & Hyp. & 1-Obj. & 8-Obj. & 16-Obj. \\
        \midrule
        SPARC~\cite{langer2022sparc} & 1 & \textbf{53\,ms} & 267\,ms & 508\,ms \\
        
        SUFLECA~\cite{sufleca2026} & 1 & 195\,ms & 2,500\,ms & 4,800\,ms\\
        \OURS{} (Ours) & 1 & 59\,ms & \textbf{63\,ms} & \textbf{69\,ms} \\
        \midrule
        DiffCAD~\cite{gao2024diffcad} & 8 & 43,000\,ms & 285,000\,ms & 443,000\,ms\\
        \OURS{} (Ours) & 8 & \textbf{60\,ms} & \textbf{75\,ms} & \textbf{91\,ms} \\
        \bottomrule
    \end{tabular}
\end{table}

\paragraph{Inference Time.}
On an RTX 3090 Ti, an image with 8 objects takes 63~ms excluding segmentation and preprocessing: 45~ms for the backbone, 8~ms for the plane head, and 10~ms for the object heads.
YOLOE segmentation adds 23~ms, for a total of 86~ms.
\cref{tab:timing} shows that our method is faster than the baselines except in the single-object case, scales better with more objects, and produces multiple hypotheses 3{,}800 times faster than DiffCAD in an 8-object scene.

\begin{table}[t]
    \centering
    \footnotesize
    \setlength{\tabcolsep}{3pt}
    \caption{\textbf{Room Structure Estimation on ScanNet.}
    Wall and floor AP on PlaneRecTR++~\cite{shi2025planerectr++} validation scenes. AP$_{\text{full}}$: full planes; AP$_{\text{frustum}}$: frustum-clipped planes; AP$_{\text{loc}}$: normal and offset only.}
    \vspace{-0.1cm}
    \label{tab:planes}
    \begin{tabular}{l ccc}
        \toprule
        Method & AP$_{\text{full}}$ & AP$_{\text{frustum}}$ &  AP$_{\text{loc}}$ \\
        \midrule
        PlaneRCNN~\cite{liu2019planercnn} & 40.1 & 46.6 & 53.2 \\
        PlaneRecTR++~\cite{shi2025planerectr++} & 37.4 & 44.9 & 52.7 \\
        Plane fitting & 42.5 & 50.5 & 57.2 \\
        \OURS{} (Ours) & \textbf{68.5} & \textbf{69.6} & \textbf{70.8} \\
        \bottomrule
    \end{tabular}
\end{table}

\begin{figure}[t]
    \centering
    \centering\includegraphics[width=0.85\linewidth]{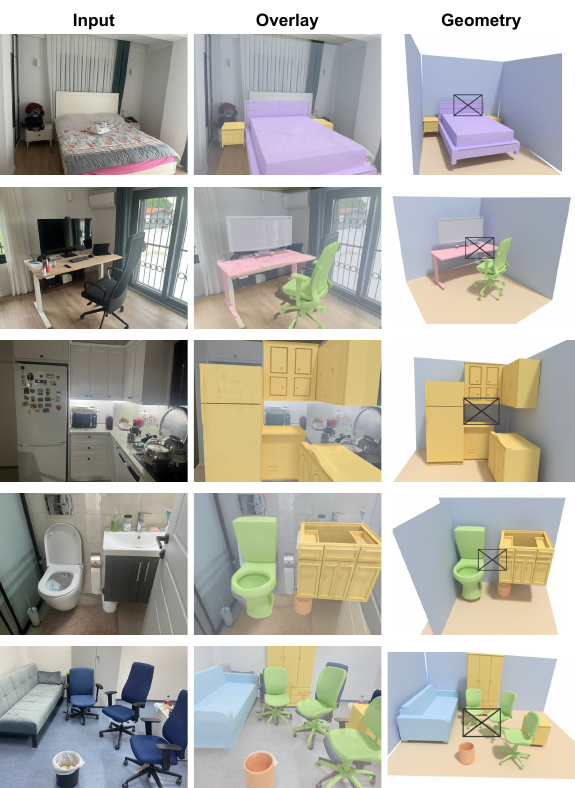}
    \caption{\textbf{Results on Images in the Wild.} Input, overlay of predicted CAD models and structure, and the same geometry from a second view. The images were taken with smartphones (ours or from~\cite{gumeli2022roca}), and their intrinsics are unknown.}
    \label{fig:wild}
\end{figure}

\subsection{Room Structure Estimation}
\label{sec:exp_structure}

\enlargethispage{\baselineskip}
\paragraph{Baselines.}
In Tab.~\ref{tab:planes}, we compare against the state-of-the-art single-image plane reconstruction methods PlaneRCNN~\cite{liu2019planercnn} and PlaneRecTR++~\cite{shi2025planerectr++}, and a simple RANSAC~\cite{fischler1981ransac} plane fitting baseline on our predicted depth. For each baseline, we select wall and floor planes using OneFormer~\cite{jain2023oneformer} and bound each plane by the range of its predicted depth.
We test both our predicted depth and the original depths used by the baselines, and report the better results.

\paragraph{Results.}
As shown in \cref{tab:planes}, \OURS{} reaches an AP$_{\text{full}}$ of 68.5, against 42.5 for the best baseline, plane fitting.
Under AP$_{\text{frustum}}$, which scores only the visible part of each plane, the gap remains large, from 50.5 to 69.6.
For plane positioning, \OURS{} improves AP$_{\text{loc}}$ from 57.2 to 70.8.

\subsection{Further Results}
\label{sec:exp_gallery}
\paragraph{Additional Qualitative Results.}
\cref{fig:gallery_scannet} shows further results on ScanNet, and \cref{fig:wild} applies \OURS{} to in-the-wild images taken outside the evaluation datasets.
Although these images differ from ScanNet in camera and lighting, our method recovers plausible CAD models and room structure.

\paragraph{Ablation Studies.}
\begin{table}[t]
    \centering
    \footnotesize
    \setlength{\tabcolsep}{3pt}
    \captionsetup[subtable]{skip=2pt}
    \caption{\textbf{Ablation Studies.} Category-average alignment (Align.) and retrieval-aware (Retr.) accuracy for (a)~retrieval strategy and (b)~backbone fine-tuning; (c)~CAD alignment and plane AP$_\text{full}$ with 1 vs.\ 2 views.}
    \vspace{-0.1cm}
\label{tab:ablations}
    \begin{subtable}[t]{0.22\linewidth}
        \centering
        \caption{Retrieval.}
        \label{tab:ab_ret}
        \begin{tabular}[t]{l c}
            \toprule
            Retr. St. & Retr. \\
            \midrule
            Embed. & 34.0 \\
            Chmf. & 33.1 \\
            Both & \textbf{35.4} \\
            \bottomrule
        \end{tabular}
    \end{subtable}\hfill
    \begin{subtable}[t]{0.26\linewidth}
        \centering
        \caption{Backbone FT.}
        \label{tab:ab_backbone}
        \begin{tabular}[t]{l cc}
            \toprule
            Bkb. & Align. & Retr. \\
            \midrule
            \cite{langer2022sparc} & 29.0 & 21.0 \\
            Froz. & 41.6 & 32.0\\
            FT & \textbf{44.8} & \textbf{35.4} \\
            \bottomrule
        \end{tabular}
    \end{subtable}\hfill
    \begin{subtable}[t]{0.32\linewidth}
        \centering
        \caption{2-View Inference.}
        \label{tab:ab_2view_cad}
        \label{tab:ab_2view_plane}
        \begin{tabular}[t]{c cc}
             \toprule
             & CAD & Plane \\
            Views & Align. & AP$_\text{full}$ \\
            \midrule
            1 & 44.8 & 68.5 \\
            2 & \textbf{45.9} & \textbf{71.0} \\
            \bottomrule
        \end{tabular}
    \end{subtable}
    \vspace{-2pt}
\end{table}

\cref{tab:ab_ret,tab:ab_backbone,tab:ab_2view_cad} show the effect of the retrieval strategy, of backbone fine-tuning, and of using an additional input view, respectively. A frozen backbone already achieves 41.6\% alignment and 32.0\% retrieval-aware accuracy; fine-tuning raises these to 44.8\% and 35.4\%. The fine-tuned MapAnything backbone retains its 2-view ability, which improves performance with an additional input view.

\paragraph{Limitations.}
As with existing CAD alignment methods, shape fidelity depends on the asset library; we do not deform retrieved models~\cite{caddeform}. Single-view ambiguity and errors in predicted geometry or segmentation can affect alignment. Evaluation uses scene-specific CAD pools, and object-layout consistency is not explicitly enforced.

\section{Conclusion}
\label{sec:conclusion}
\enlargethispage{\baselineskip}
We introduce \OURS{}, a feed-forward method that retrieves and aligns furniture CAD models and estimates room structure from a single RGB image. Shared geometric features support object-normalized regression, while complementary CAD-free and CAD-conditioned heads provide inexpensive alignment hypotheses. \OURS{} improves CAD alignment and room structure estimation on ScanNet, generalizes zero-shot to Pix3D and SCRREAM for CAD alignment, and runs at interactive speed. These results pave the way toward asset-based scene understanding: turning images into structured environments that machines can reason about, interact with, and reuse.

\FloatBarrier

{
    \small
    \bibliographystyle{ieeenat_fullname}
    \bibliography{references}
}

\clearpage
\appendix
\renewcommand{\topfraction}{0.95}
\renewcommand{\bottomfraction}{0.95}
\renewcommand{\textfraction}{0.05}
\renewcommand{\floatpagefraction}{0.8}
\renewcommand{\dbltopfraction}{0.95}
\renewcommand{\dblfloatpagefraction}{0.8}
\setcounter{topnumber}{3}
\setcounter{dbltopnumber}{3}
\setcounter{totalnumber}{4}
\captionsetup{skip=10pt}
\setlength{\textfloatsep}{20pt plus 2pt minus 4pt}
\setlength{\dbltextfloatsep}{20pt plus 2pt minus 4pt}
\setlength{\floatsep}{12pt plus 2pt minus 2pt}
\setlength{\dblfloatsep}{12pt plus 2pt minus 2pt}
\setlength{\intextsep}{12pt plus 2pt minus 2pt}

\section*{Appendix}
This appendix is organized in two sections.
\cref{sec:supp_results} presents additional results.
\cref{sec:supp_details} gives the architecture and training details that \cref{sec:method} leaves out.

\section{Additional Results}
\label{sec:supp_results}
\begin{figure}[!b]
    \centering
    \includegraphics[width=0.99\linewidth]{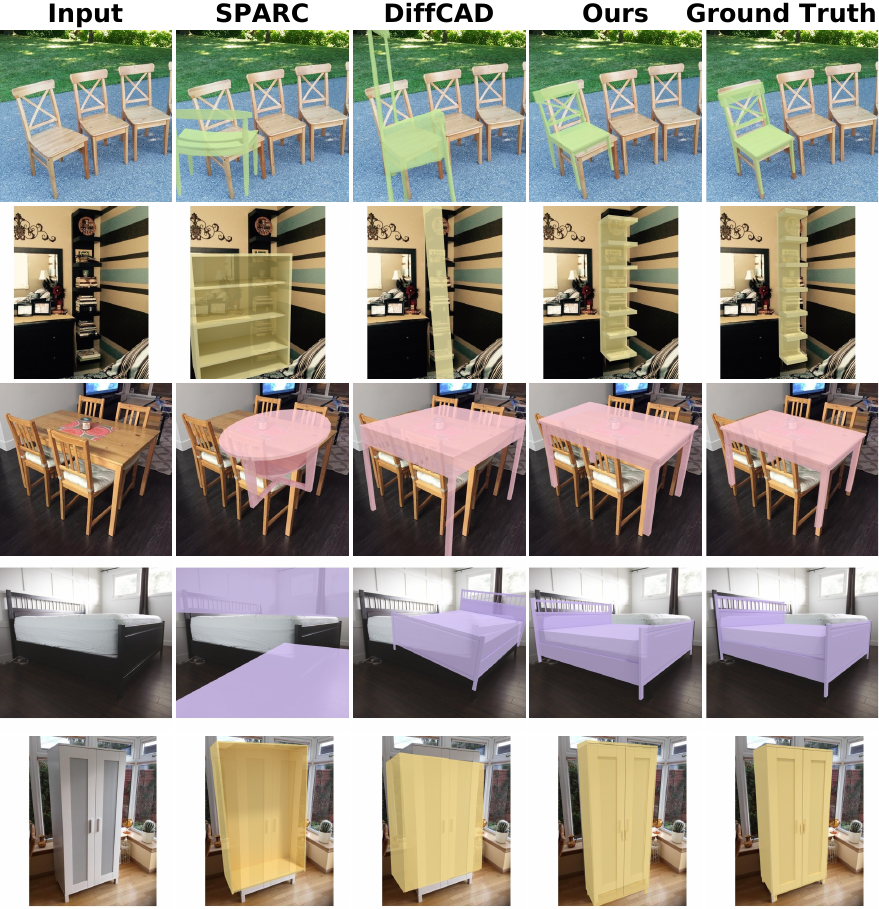}
    \vspace{-2mm}    \caption{\textbf{Qualitative Comparison on Pix3D.} Each row shows one input image and the CAD models placed by the compared methods and by \OURS{}. We compare against SPARC and DiffCAD baselines.}
    \label{fig:supp_pix3d}
    \vspace{-4mm}\end{figure}

\paragraph{Qualitative Comparisons on Pix3D.}
\cref{fig:supp_pix3d} compares the CAD models placed by \OURS{} with those of the SPARC~\cite{langer2022sparc} and DiffCAD~\cite{gao2024diffcad} baselines on Pix3D. Our method is robust to outdoor scenes (image 1), bright daylight (image 3), unusual aspect ratios (images 2 and 5), and occlusion (image 3).

\begin{figure}[!t]
    \centering
    \includegraphics[width=0.85\linewidth]{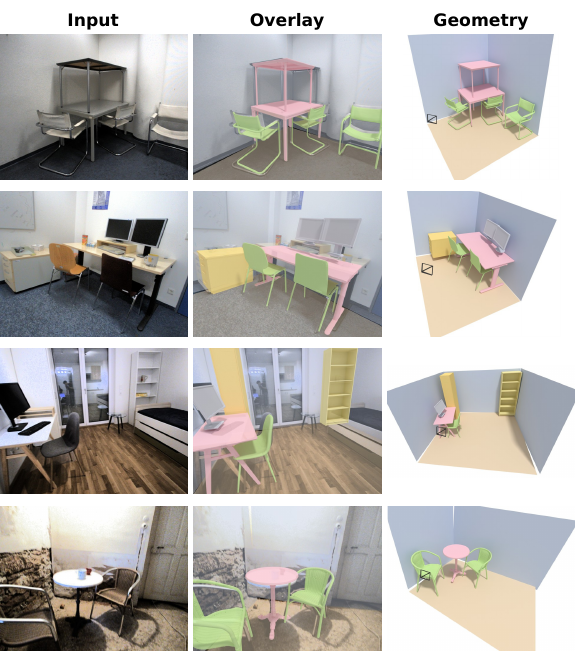}
    \vspace{-2mm}    \caption{\textbf{Zero-Shot Scene Predictions on SCRREAM.} Each row shows one input image and the CAD models and room structure predicted by \OURS{} without any training on SCRREAM. Images are histogram-equalized for better visibility.}
    \label{fig:supp_scrream}
    \vspace{-4mm}\end{figure}

\paragraph{Zero-Shot Scene Predictions on SCRREAM.}
\cref{fig:supp_scrream} shows scene predictions on SCRREAM, a dataset that \OURS{} was not trained on. Our method handles complex multi-object layouts even without training on SCRREAM.

\begin{figure*}[!t]
    \centering
    \includegraphics[width=0.90\textwidth]{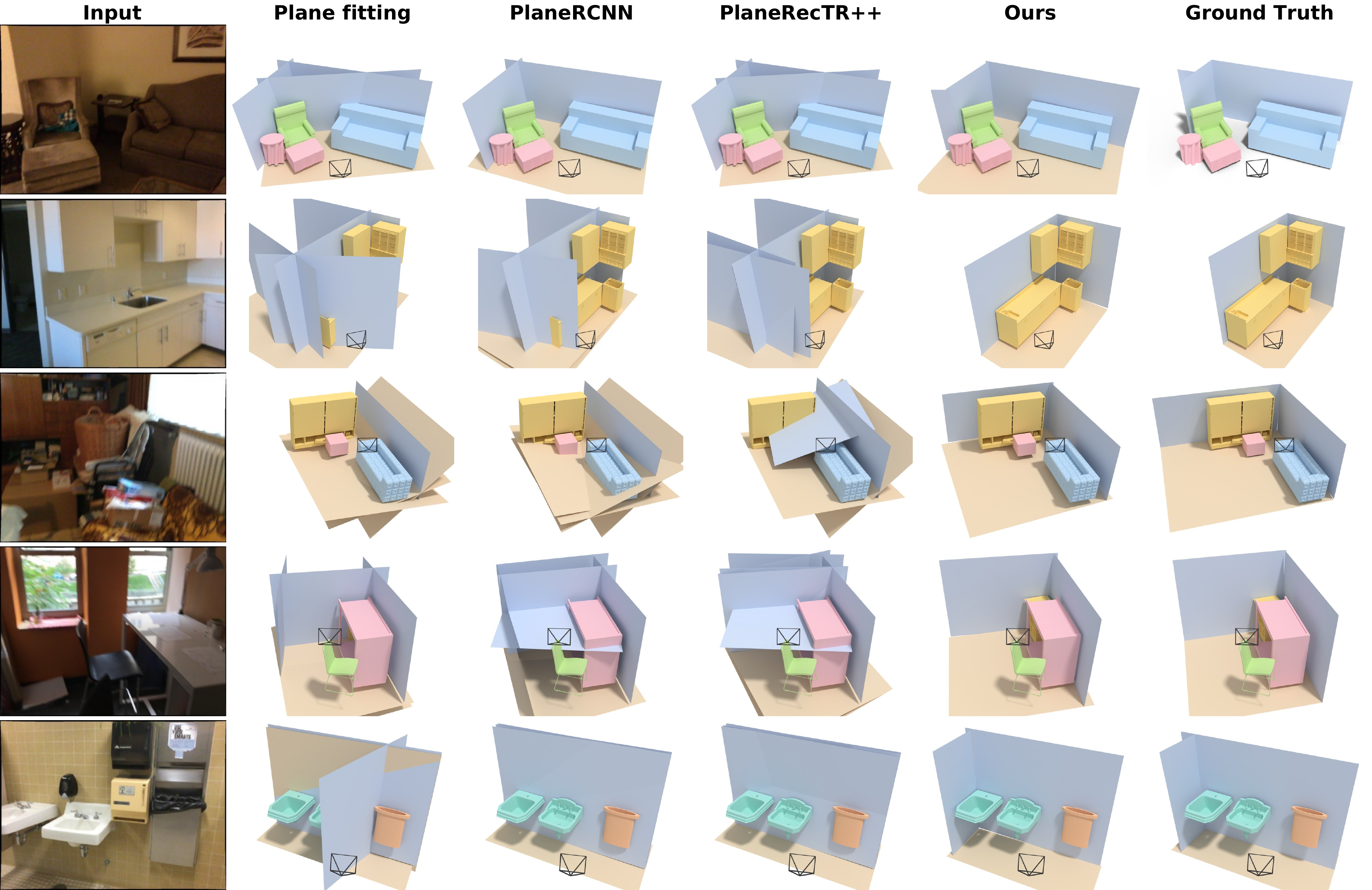}
    \vspace{-2mm}    \caption{\textbf{Qualitative Comparison of Planes.} Each row shows one input image and the room-structure planes (walls, floor, ceiling) predicted by plane fitting, PlaneRCNN, PlaneRecTR++, and by \OURS{}, next to the ground truth. Since the baselines do not predict objects, we visualize all methods with the ground-truth CAD alignments.}
    \label{fig:supp_planes}
    \vspace{-4mm}\end{figure*}

\paragraph{Qualitative Comparison of Planes.}
\cref{fig:supp_planes} compares the room-structure planes predicted by \OURS{} with those of the baselines~\cite{liu2019planercnn, shi2025planerectr++}. Plane fitting is performed on the depth predicted by our MapAnything estimator~\cite{keetha2025mapanything}. In challenging viewpoints where most of the planes are occluded or only partially visible in the image, our method produces accurate results, while the baselines fail.

\begin{figure}[!t]
    \centering
    \includegraphics[width=0.99\linewidth]{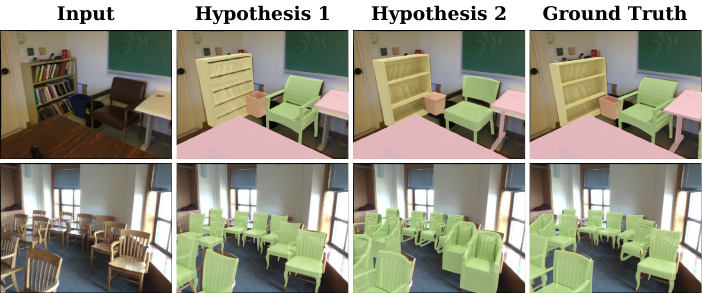}
    \vspace{-2mm}    \caption{\textbf{Multi-Hypothesis Alignments.} For each object, 2 CAD retrieval and alignment hypotheses predicted by \OURS{} are overlaid on the input image.}
    \label{fig:supp_multihyp}
    \vspace{-4mm}\end{figure}

\paragraph{Multi-Hypothesis Alignments.}
\cref{fig:supp_multihyp} shows the multiple CAD hypotheses that \OURS{} predicts for each object. Our additional pose predictions and the resulting geometry-based retrieval provide further CAD alignment hypotheses.

\begin{figure}[!t]
    \centering
    \includegraphics[width=0.99\linewidth]{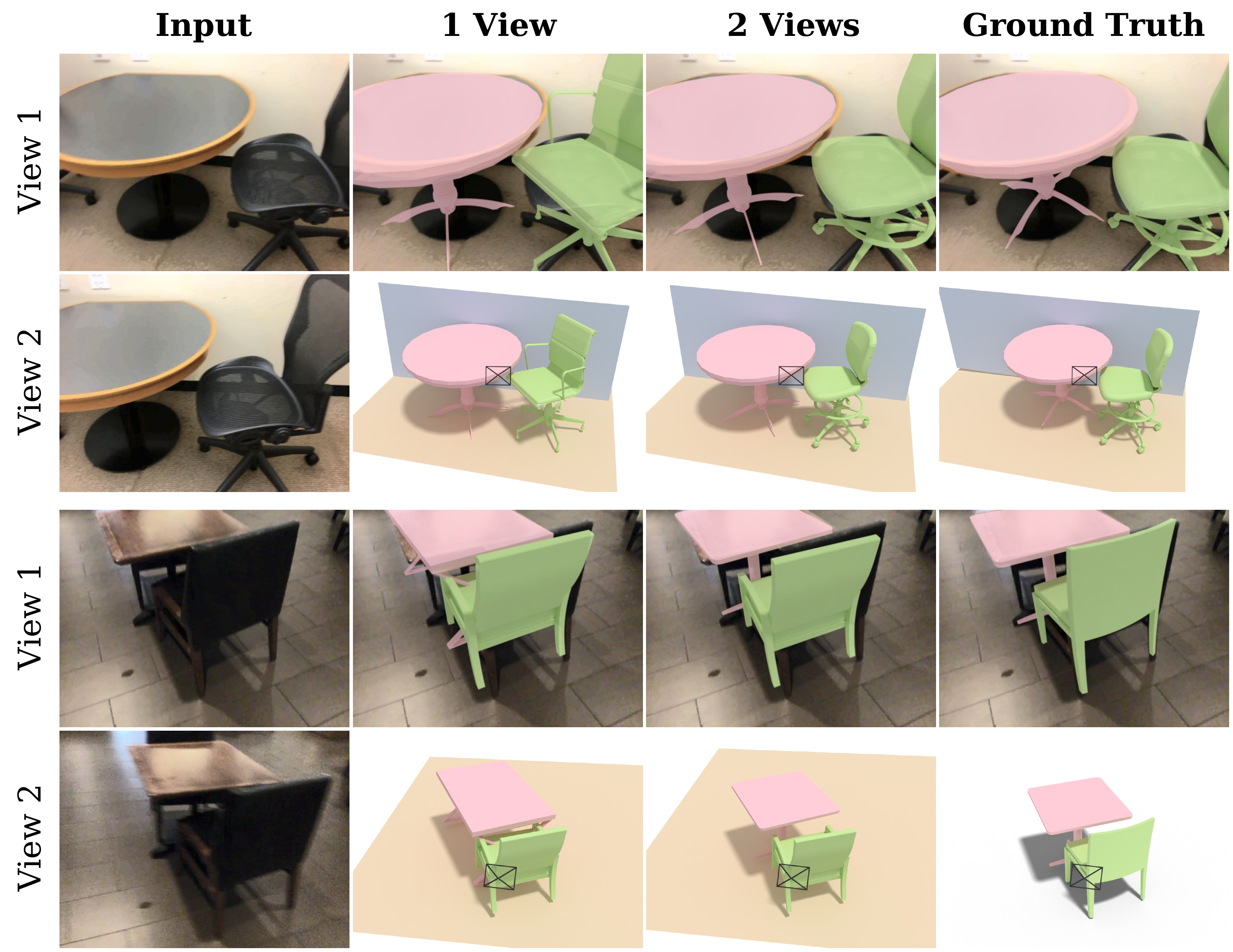}
    \vspace{-2mm}    \caption{\textbf{Two-View Predictions.} \OURS{} predicts CAD models of the same room, although fine-tuned only on single images. The alignments of the chair in the top image and the table in the bottom image are corrected by an additional view.}
    \label{fig:supp_twoview}
    \vspace{-4mm}\end{figure}

\paragraph{Two-View Predictions.}
\cref{fig:supp_twoview} shows predictions of \OURS{} from two views of the same room. Having an additional view helps resolve CAD retrieval and alignment ambiguities by de-occluding objects. 

\paragraph{Effect of Segmentation.}
\cref{tab:supp_segmentation} shows how the quality of the input instance segments and the category filter in retrieval affect \OURS{}. The category filter determines whether the retrieval pool excludes all categories other than the one given by the segmenter.
We compare the ground-truth segments with the predictions of YOLOE, the segmenter used in our pipeline, and of SAM~3~\cite{carion2025sam3} prompted with 13 category prompts\footnote{The 13 prompts are: chair, toilet, table, sofa, bed, trash can, cabinets, bathroom vanity, sink, bathtub, bookshelf, monitor, and tv.}, and keep everything else fixed.
Moving from ground-truth to fine-tuned YOLOE segments lowers the category-average alignment accuracy from 49.9\% to 44.8\% and the retrieval-aware accuracy from 39.5\% to 35.4\%.
SAM~3 is a further 6.5 points lower in alignment and 5.1 points lower in retrieval. These observations show that the quality of the segments directly limits the final accuracy, although our method retains a notable portion of its performance even with zero-shot SAM~3 segments.
The same ordering holds for the instance average and with the category filter off.
Zero-shot YOLOE is the weakest segmenter, with 29.4\% alignment and 22.5\% retrieval-aware accuracy when the category filter is on.

Turning the category filter off costs 4.0 alignment and 3.1 retrieval points with ground-truth segments and 1.4 and 0.9 points with the fine-tuned YOLOE.
With the zero-shot segmenters, however, category filtering hurts: turning it off improves alignment by 0.9 points for zero-shot YOLOE and 0.2 points for SAM~3, and retrieval by 0.2 and 0.1 points, respectively.
This is due to misclassified segments, where a wrongly predicted segment category removes the correct CAD model from the retrieval pool.

\begin{table}[t]
    \centering
    \footnotesize
    \setlength{\tabcolsep}{3pt}
    \setlength{\extrarowheight}{1.5pt}
    \caption{\textbf{Effect of Segmentation.}
    Alignment and retrieval-aware alignment accuracy (\%) on ScanNet with ground-truth (GT), YOLOE, and SAM~3 segments, with the retrieval category filter on or off, as category (cat.) and instance (inst.) averages.
    Retrieval uses the same-decides rule in all rows.
    The best result of each column is in bold, and the best result among the predicted segments is underlined. The best result within each segmenter is in italics.}
    \label{tab:supp_segmentation}
    \begin{tabular}{l c cc cc}
        \toprule
        & & \multicolumn{2}{c}{Alignment} & \multicolumn{2}{c}{Retrieval-Aware} \\
        \cmidrule(lr){3-4} \cmidrule(lr){5-6}
        Segments & cat. flt. & cat. avg. & inst. avg. & cat. avg. & inst. avg. \\
        \midrule
        \multirow{2}{*}{GT} & on & \textbf{\textit{49.9}} & \textbf{\textit{55.6}} & \textbf{\textit{39.5}} & \textbf{\textit{42.1}} \\
        & off & 45.9 & 51.6 & 36.4 & 39.0 \\
        \midrule
        \multirow{2}{*}{YOLOE fine-tuned} & on & \underline{\textit{44.8}} & \underline{\textit{48.9}} & \underline{\textit{35.4}} & \underline{\textit{37.4}} \\
        & off & 43.4 & 47.5 & 34.5 & 36.3 \\
        \midrule
        \multirow{2}{*}{YOLOE zero-shot} & on & 29.4 & 33.8 & 22.5 & 24.5 \\
        & off & \textit{30.3} & \textit{35.5} & \textit{22.7} & \textit{25.3} \\
        \midrule
        \multirow{2}{*}{SAM~3 zero-shot} & on & 38.3 & 41.4 & 30.3 & 31.1 \\
        & off & \textit{38.5} & \textit{41.8} & \textit{30.4} & \textit{31.4} \\
        \bottomrule
    \end{tabular}
    \vspace{-2pt}
\end{table}

\section{Architecture and Training Details}
\label{sec:supp_details}
This section gives the details that \cref{sec:method} leaves out, using the same notation.

\subsection{Image Encoding}
MapAnything uses a DINOv2 ViT-G encoder~\cite{oquab2024dinov2} with patch size 14.
At an input width of 392 pixels, the token map $F = [F_{\text{dino}}; F_{\text{geo}}]$ is a $21 \times 28$ grid with $2 \times 1536$ channels.
During training, we randomly jitter each ground-truth box such that the jittered box keeps an IoU between 0.5 and 1 with the original box.

\subsection{Object Tokens}
One token of $F$ covers $14 \times 14$ pixels, so the $8 \times 8$ RoIAlign grid is coarse for small objects.
We therefore sample the geometry more densely: $\mathcal{P}_i$ holds the points of $X$ on a $24 \times 24$ grid inside $b_i$ that fall inside $m_i$, and their centroid is
\begin{equation}
    c_i = \frac{1}{\lvert \mathcal{P}_i \rvert} \sum_{p \in \mathcal{P}_i} p.
\end{equation}
Pooling the normalized points $\hat{p}$ and their validity to the $8 \times 8$ grid gives $\hat{p}_{i,k}$ and the mask coverage $a_{i,k}$.
The embedding of cell $k = 1, \dots, 64$ is
\begin{align}
    x_{i,k} &= \mathrm{MLP}_{\text{roi}}(F^{\text{roi}}_{i,k}) + \mathrm{MLP}_{\text{geo}}(\hat{p}_{i,k}) + \mathrm{MLP}_{\text{mask}}(a_{i,k}) \notag \\
    &\quad + E_{\gamma}(\gamma_i) + e_k,
\end{align}
where $E_{\gamma}$ embeds the radius by soft binning.
The normalized intrinsics are $\kappa = (f_x / W, f_y / H, c_x / W, c_y / H, \delta_K)$, where the flag $\delta_K$ tells whether $K$ was given.
Every MLP of the object path has the form $\mathrm{MLP}(x) = W_2\, \mathrm{GELU}(W_1 x + b_1) + b_2$ with 768 hidden units, except the feed-forward MLP of the transformer layers.
The sequence $T_i$ has 70 tokens, and only the 64 cell tokens carry a position embedding.

\subsection{Transformer Layers}
\paragraph{Encoder Layer.}
The object heads use pre-normalized encoder layers of width 768.
Denoting by $\mathrm{MHSA}$ multi-head self-attention with 12 heads and by $\mathrm{LN}$ a LayerNorm, $H^{l} = \mathrm{TransformerLayer}(H^{l-1})$ computes
\begin{align}
    \tilde{H}^{l} &= H^{l-1} + \mathrm{MHSA}\big(\mathrm{LN}(H^{l-1})\big), \notag \\
    H^{l} &= \tilde{H}^{l} + \mathrm{MLP}_{\text{ffn}}\big(\mathrm{LN}(\tilde{H}^{l})\big),
\end{align}
where $\mathrm{MLP}_{\text{ffn}}$ has 3072 hidden units.
We use no dropout.
The readout tokens are the last four positions of $T_i$, and the head reads them as
\begin{equation}
    \big[ h^{t}_i, h^{q}_i, h^{s}_i, h^{z}_i \big] = \mathrm{LN}(H^{L})_{67:70}.
\end{equation}

\paragraph{Decoder Layer.}
The plane decoder uses pre-normalized decoder layers of width 256 with 8 attention heads.
With learned query contents $\mathbf{Q}^{0} \in \mathbb{R}^{Q \times 256}$ and learned query positions $\mathbf{P}$, $\mathbf{Q}^{l} = \mathrm{DecoderLayer}(\mathbf{Q}^{l-1}, M)$ computes
\begin{align}
    \bar{\mathbf{Q}} &= \mathbf{Q}^{l-1} + \mathbf{P}, \notag \\
    \mathbf{Q}' &= \bar{\mathbf{Q}} + \mathrm{MHSA}\big(\mathrm{LN}(\bar{\mathbf{Q}})\big), \notag \\
    \mathbf{Q}'' &= \mathbf{Q}' + \mathrm{MHCA}\big(\mathrm{LN}(\mathbf{Q}'), M\big), \notag \\
    \mathbf{Q}^{l} &= \mathbf{Q}'' + \mathrm{MLP}_{\text{ffn}}\big(\mathrm{LN}(\mathbf{Q}'')\big),
\end{align}
where $\mathrm{MHCA}$ is multi-head cross-attention with $M$ as keys and values, and $\mathrm{MLP}_{\text{ffn}}$ has 1024 hidden units.

\subsection{Pose and Retrieval Heads}
\paragraph{Pose.}
We initialize the pose outputs to zero translation, the identity rotation and unit extents.
For an object with a rotational symmetry about the up axis, $\mathcal{G}_i$ is the set of its equivalent ground-truth rotations with both quaternion signs, and the rotation target is
\begin{equation}
    q^{*}_i = \arg\min_{q \in \mathcal{G}_i} \lVert q_i - q \rVert_1.
\end{equation}
The extent target $\hat{s}^{*}_i$ is permuted to match $q^{*}_i$.

\paragraph{Correctness Score.}
Each head computes its score from the sum of its pose readouts and trains it with
\begin{gather}
    \rho_i = \sigma\big(\mathrm{MLP}_{\rho}(h^{t}_i + h^{q}_i + h^{s}_i)\big), \qquad
    \mathcal{L}_{\text{corr}} = \mathrm{BCE}(\rho_i, y_i), \notag \\
    y_i = \mathbf{1}\big[\, e^{R}_i < 20^{\circ} \wedge e^{t}_i < 20\,\text{cm} \wedge e^{s}_i < 20\% \,\big],
\end{gather}
where $e^{R}_i$, $e^{t}_i$ and $e^{s}_i$ are the errors of the current prediction and $y_i$ receives no gradient.

\paragraph{Retrieval.}
The embedding $z_i$ has 1024 dimensions, and $E(\cdot)$ is the global feature of a render.
An auxiliary cross-entropy $\mathcal{L}_{\text{cls}}$ over the CAD categories acts on the retrieval readout $h^{z}_i$.

\paragraph{Retrieval-Augmented Head.}
The CAD tokens follow the readout tokens, so this head attends over 74 tokens, and its readout tokens sit at the same positions as in $T_i$.
It predicts the match probability $\mu_i$ that the offered CAD $S$ is the object's own, trained with $\mathcal{L}_{\text{match}} = \mathrm{BCE}(\mu_i, \mathbf{1}[S = S^{*}_i])$.
During training, the offered CAD is the object's own CAD with probability 0.6, another CAD from the same scene with 0.2, a random CAD of the same category with 0.15, and a random CAD from the whole database with 0.05.

\paragraph{Object Objective.}
The full object loss is
\begin{align}
    \mathcal{L}_{\text{obj}} &= \sum_{h} \big( \mathcal{L}^{h}_{\text{pose}} + \lambda_{\text{corr}}\,\mathcal{L}^{h}_{\text{corr}} \big) + \mathcal{L}_{\text{ret}} + \mathcal{L}_{\text{aux}}, \notag \\
    \mathcal{L}_{\text{aux}} &= \lambda_{\text{match}}\,\mathcal{L}_{\text{match}} + \lambda_{\text{cls}}\,\mathcal{L}_{\text{cls}} + \lambda_{\text{fix}}\,\mathcal{L}_{\text{fix}},
\end{align}
where $\mathcal{L}_{\text{fix}}$ is a per-image regression from $f_{\text{glob}}$ to the log ratio between the ground-truth and the predicted depth of the object centers.

\subsection{Plane Decoder}
\paragraph{Memory.}
The memory is $M = \mathrm{Linear}(\mathrm{LN}(F)) + \mathrm{PE} + \phi_n(N)$.
To compute $N$, our method estimates per-pixel normals from $X$ under a stop-gradient and pools them per cell, together with the cell's depth and viewing ray.

\paragraph{Readout.}
After every layer, shared heads read out each query $\tilde{q}_j = \mathrm{LN}(\mathbf{Q}^{l})_j$,
\begin{align}
    (n_j, \beta_j, u_j, a_j, \eta_j) &= W_{\text{geo}}\, \mathrm{GELU}\big(\mathrm{MLP}_{\text{geo}}(\tilde{q}_j)\big), \notag \\
    \ell_j &= W_{\text{cls}}\, \tilde{q}_j, \notag \\
    \mathbf{m}_j &= \mathrm{MLP}_{\epsilon}(\tilde{q}_j)^{\top} \psi(M) / \sqrt{256},
\end{align}
with class logits $\ell_j$ over wall, floor, ceiling and no plane, mask logits $\mathbf{m}_j$ on the token grid and a linear projection $\psi$.
The normal $n_j$ is normalized to unit length, the axis $a_j$ is made orthogonal to it, and $d_{\text{ref}}$ is the median predicted depth of the image.

\paragraph{Matching and Loss.}
For a prediction $j$ and a ground-truth plane $k$, the matching cost is
\begin{align}
    C_{jk} &= -p_j(c_k) + (1 - n_j^{\top} n_k) + \lvert \log d_j - \log d_k \rvert \notag \\
    &\quad + \mathrm{CD}(\mathcal{V}_j, \mathcal{V}_k) / d_k + \big( 1 - \mathrm{Dice}(\mathbf{m}_j, \mathbf{m}_k) \big),
\end{align}
where $p_j(c_k)$ is the predicted probability of the ground-truth class, $\mathrm{CD}$ is the Chamfer distance between the rectangle corners $\mathcal{V}$, which is invariant to their order, and $\mathbf{m}$ are the masks.
On the matching $\sigma$, the plane loss is
\begin{align}
    \mathcal{L}_{\text{plane}} = \mathcal{L}_{\text{CE}} + \sum_{(j,k) \in \sigma} \big( &\mathcal{L}^{jk}_{\text{geo}} + \mathcal{L}_{\text{BCE}}(\mathbf{m}_j, \mathbf{m}_k) \notag \\
    &+ \mathcal{L}_{\text{dice}}(\mathbf{m}_j, \mathbf{m}_k) \big),
\end{align}
where $\mathcal{L}_{\text{CE}}$ is a cross-entropy over all queries with weight 0.1 for the no-plane class, $\mathcal{L}^{jk}_{\text{geo}}$ applies the geometric terms of $C_{jk}$, and the dice loss follows~\cite{milletari2016vnet}.

\subsection{Training}
We use a weight decay of 0.05 and 1000 warmup iterations (500 in the plane stage), and we clip the gradient norm of each parameter group to 1.0.
We set the loss weights to $\lambda_{\text{corr}} = \lambda_{\text{match}} = \lambda_{\text{cls}} = 0.2$, $\lambda_{\text{fix}} = 0.1$ and $\lambda_{\text{MA}} = 1$.
The object heads have about 103M trainable parameters, and the fine-tuned part of MapAnything has 512M.

\FloatBarrier

\end{document}